\ifdefined\pdfminorversion\pdfminorversion=7\relax\fi
\documentclass[10pt,twocolumn,letterpaper]{article}

\usepackage[pagenumbers]{cvpr} 

\makeatletter
\patchcmd{\@maketitle}{\vspace*{12pt}}{\vspace*{6pt}}{}{\PackageError{layout}{Author spacing patch failed}{}}
\patchcmd{\@maketitle}{\vspace*{24pt}}{\vspace*{12pt}}{}{\PackageError{layout}{Title spacing patch failed}{}}
\patchcmd{\abstract}{\vspace*{12pt}}{\vspace*{8pt}}{}{\PackageError{layout}{Abstract spacing patch failed}{}}
\patchcmd{\endabstract}{\vspace*{12pt}}{\vspace*{10pt}}{}{\PackageError{layout}{Abstract end spacing patch failed}{}}
\makeatother

\usepackage{microtype}
\AtBeginDocument{\microtypesetup{activate=false}}

\definecolor{cvprblue}{rgb}{0.21,0.49,0.74}
\usepackage[pagebackref,breaklinks,colorlinks,allcolors=cvprblue]{hyperref} 

\usepackage{pgfplots}
\pgfplotsset{compat=1.18}
\usepackage{multirow}

\def\confName{CVPR}
\def\confYear{2027}

\title{Hierarchy-Guided Query Learning with Localization-Aware Selection for Open-Vocabulary Object Detection}

\author{%
\normalsize Jingzhou Chen$^{1}$\quad Dexin Chen$^{1}$\quad Puxin Feng$^{1}$\quad
\normalsize Fengchao Xiong$^{1}$\quad Yuntao Qian$^{2}$\quad Liang Xiao$^{1}$\\
\normalsize $^{1}$Nanjing University of Science and Technology\quad $^{2}$Zhejiang University\\
{\tt\small \{jzchen, chendexin, fpx, fcxiong, xiaoliang\}@njust.edu.cn, ytqian@zju.edu.cn}}

\hypersetup{pdftitle={Hierarchy-Guided Query Learning with Localization-Aware Selection for Open-Vocabulary Object Detection},pdfauthor={Jingzhou Chen, Dexin Chen, Puxin Feng, Fengchao Xiong, Yuntao Qian, Liang Xiao}}

\begin{document}
\maketitle
\begin{abstract}
Open-vocabulary object detection (OVD) detects objects of arbitrary categories specified by text, including novel categories without box annotations.
Since users query objects at different semantic levels, \eg, ``truck'' or ``dump truck,'' recent studies have introduced category hierarchies into OVD. However, their detectors still treat categories as unrelated labels. Two issues remain:
(1) object queries are not explicitly taught how a category relates to its parent, so parent knowledge learned from base categories is not passed on to novel children; and
(2) even a correct category score does not indicate how accurately a box covers the object, while existing remedies treat every unannotated region as background and thus suppress novel objects.
To address these issues, we propose hierarchy-guided query learning (HQL) with localization-aware selection (LAS) for Transformer-based OVD.
HQL supervises object queries at both the parent and child levels and modulates each child score by its parent score with a learnable exponent. It further fuses detector scores with region-level scores from a frozen vision--language model.
LAS predicts a class-agnostic IoU supervised only on queries that overlap annotated objects, without treating the remaining regions as background, and combines it with category scores to select encoder queries and rank final detections.
On two hierarchically annotated datasets, our method achieves the best overall balance between base and novel categories at both semantic levels among the compared two-stage, Transformer-based, and hierarchy-aware methods.
\end{abstract}
\vspace{-15pt}    
\section{Introduction}
\label{sec:intro}

\begin{figure}
    \centering
    \includegraphics[width=1.0\linewidth]{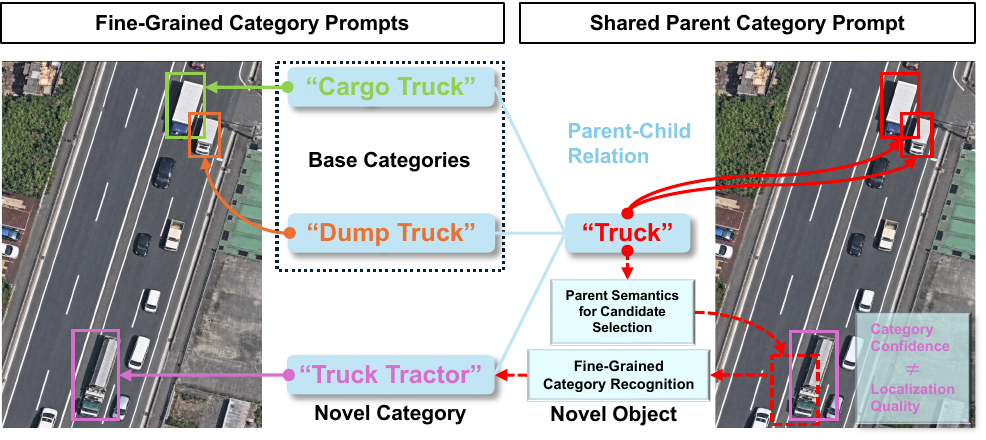}
    \caption{Using a parent-category prompt expands the set of objects from one subclass to all subclasses under that parent. The illustrated base and novel categories share the parent ``truck,'' which can support novel object search when fine-grained recognition is uncertain. However, category confidence alone does not guarantee accurate localization, motivating the joint learning of hierarchical semantics and localization quality in object queries.}
    \label{fig:motivation}
    \vspace{-15pt}
\end{figure}

Open-vocabulary object detection (OVD)~\cite{zareian2021open,gu2022openvocabulary,wu2024towards} extends closed-set detection to arbitrary categories specified by text. It is commonly evaluated on disjoint base and novel categories, with box annotations available only for base categories. In practice, users query objects at different semantic levels according to their knowledge and task requirements. For example, the same object may be requested as a ``truck'' or a ``dump truck''. An open-vocabulary detector should therefore localize objects and recognize them at the requested level. Detectors that ignore the category hierarchy perform inconsistently across vocabulary granularities~\cite{liu2024shine}, whereas modeling hierarchical relations has benefited fine-grained~\cite{chen2026balanced}, few-shot~\cite{zhang2022hierarchical}, and open-world~\cite{doan2024hyp} detection.
Moreover, as illustrated in Fig.~\ref{fig:motivation}, a novel category often shares ancestors with base categories, offering a potential basis for transferring knowledge from base to novel categories. In our setting, the category hierarchy is provided by the dataset annotations, and base and novel categories are split at its leaf level and thus share parent categories.

Recent studies have introduced category hierarchies into OVD by enriching text classifiers with hierarchy-aware descriptions or prompts~\cite{liu2024shine,xu2025addressing,wang2026hierarchical}, deriving training labels from language hierarchies~\cite{huang2024openvocabulary,Lee_2026_CVPR}, and calibrating region predictions~\cite{wang2026hierarchical}.
These methods use the hierarchy on the text side or as a source of labels, but the detector itself still treats categories as unrelated labels.
The same holds for Transformer-based OVD detectors~\cite{liu2024grounding,wang2024ov,du2024lami}. Each object query is scored against the text embedding of every category independently, both in the classification loss and in encoder query selection. As a result, object queries are not explicitly taught how a category relates to its parent, so what is learned for a parent from base categories is not passed on to its novel children.
Moreover, the category hierarchy plays no role in deciding which encoder tokens become object queries. Although GUIDED~\cite{li2025guided} selects queries with a coarse subject, the subject is parsed from an attribute description rather than a category hierarchy.
How to bring the category hierarchy into both the learning and the selection of object queries therefore remains open.

Bringing the hierarchy into query classification raises a second challenge, since a high category score does not guarantee an accurate box. For example, a box covering only part of a truck tractor may still receive a high score for ``truck,'' as illustrated in Fig.~\ref{fig:motivation}. Accordingly, parent-level evidence indicates that an object is present, but not how accurately the box covers it.
Closed-set detectors address this mismatch by making the ranking score reflect localization quality, either predicting the IoU of each box with a separate branch~\cite{jiang2018acquisition} or using the IoU as the classification target~\cite{zhang2021varifocalnet,zhao2024detrs}.
Among them, RT-DETR~\cite{zhao2024detrs} is particularly relevant to our setting, as it uses classification scores that jointly reflect class confidence and localization quality to select initial object queries. Under its training objective, predictions not matched to any annotated object receive zero targets for all classes.
In OVD, however, the absence of an annotation does not imply the absence of an object, so unannotated novel objects are suppressed and removed at query selection~\cite{kim2022learning,Lee_2026_CVPR}.
How to estimate localization quality for query selection and detection ranking without suppressing unannotated novel objects is the second problem we address.

To make object queries learn the hierarchy, we propose hierarchy-guided query learning (HQL), which trains each object query to predict categories at both the parent and child levels.
Since a child should be supported by evidence for its parent, YOLO9000~\cite{redmon2017yolo9000} models a child's probability as the product of its parent's probability and its conditional probability given the parent. However, a direct product propagates parent errors to the children~\cite{zhang2022hierarchical,zhang2025beyond}, as a low parent confidence suppresses the child even when the evidence for the child itself is strong.
Similar to BOUND~\cite{zhang2025beyond}, HQL therefore multiplies each child score by its parent score raised to a learnable, category-specific exponent, which adjusts how strongly the parent affects each child. Unlike BOUND, which targets open-world detection with a fixed classification head, our coupling operates on category text embeddings and extends to novel categories named at test time. We further stop the gradient of incorrect sibling categories from reaching the parent score, so that penalizing a wrong child does not suppress the correct parent.
To reduce the bias towards base categories, HQL also fuses the classification score of each query with a region-level score from a frozen vision--language model~\cite{radford2021learning}.
In encoder query selection, each token is ranked by its maximum similarity over the categories of both levels, so that a novel object can be retained through its parent category.

To estimate localization quality without suppressing novel objects, we introduce localization-aware selection (LAS).
OLN~\cite{kim2022learning} shows that objectness learned purely from localization quality, without background sampling, generalizes to unseen categories better than classification-based objectness.
Following this principle, LAS predicts a class-agnostic IoU for each query with a separate head and supervises it only on positive regions, \ie, matched queries and unmatched queries that sufficiently overlap an annotated object, using the IoU between each predicted box and the corresponding annotated box as the target.
The remaining unmatched queries are ignored rather than assigned zero quality, so unannotated novel objects are never penalized by this objective.
LAS then combines the predicted IoU with the semantic scores in both encoder query selection and final detection ranking. The semantic score indicates which category a query matches, and the predicted IoU indicates how accurately its box covers the object. Both are predicted from shared queries, so that each selected query carries semantic and localization evidence at the same time.

In conclusion, the main contributions of this paper can be summarized as follows:
\begin{itemize}
  \item We point out that existing hierarchy-aware OVD detectors still classify each category independently, and propose HQL, which makes object queries learn parent--child relations through adaptive parent-conditioned scoring.
  \item We introduce LAS, which learns class-agnostic IoU without background negatives and combines it with semantic scores over both levels in query selection and detection ranking, so that the selected queries are both semantically relevant and accurately localized.
  \item Experiments on two hierarchically annotated datasets with two Transformer-based detectors demonstrate the effectiveness and generality of the proposed method.
\end{itemize}

\section{Related Work}\label{sec:relatedwork}

\subsection{Open-Vocabulary Object Detection}
Existing OVD methods extend recognition beyond box-annotated categories mainly in three ways: (1) distilling or aligning region features with vision--language models (VLMs)~\cite{gu2022openvocabulary,kuo2023openvocabulary}; (2) learning from image-level labels or captions~\cite{zareian2021open,zhou2022detecting}; and (3) language-guided detection with Transformer architectures~\cite{zang2022open,wu2023cora,liu2024grounding,wang2024ov,du2024lami,li2025guided}.
Detic~\cite{zhou2022detecting} expands detector vocabularies by training region classifiers with image-level labels.
F-VLM~\cite{kuo2023openvocabulary} keeps a VLM frozen and fuses its region-level scores with detector scores, a score fusion that we also adopt.
Among Transformer-based detectors, Grounding DINO~\cite{liu2024grounding} integrates language into feature enhancement, query selection, and decoding.
OV-DINO~\cite{wang2024ov} unifies heterogeneous training data in a detection-centric format and uses language-aware query selection and fusion. LaMI-DETR~\cite{du2024lami} enriches concept representations with language-model-generated descriptions and inter-category similarity to mitigate overfitting to base categories.
These detectors score each object query against every category independently, in both classification and query selection.
Closest to ours, GUIDED~\cite{li2025guided} splits each fine-grained name into a coarse subject and attributes, selects queries with the subject alone, and fuses coarse and fine scores with a fixed weight.
In contrast, our method teaches object queries the parent--child category relations, learns how strongly each parent affects its children, and accounts for localization quality during query selection.

\subsection{Hierarchical Category Modeling in Detection}
Within OVD, category hierarchies have been used in three ways:
(1) hierarchy-enriched text classifiers~\cite{liu2024shine,xu2025addressing,wang2026hierarchical}; (2) hierarchy-derived supervision~\cite{huang2024openvocabulary,Lee_2026_CVPR}; and (3) prediction calibration~\cite{wang2026hierarchical}.
SHiNe~\cite{liu2024shine} aggregates embeddings of hierarchy-aware category descriptions into text classifiers to improve robustness across vocabulary granularities, and GraSecon~\cite{xu2025addressing} refines category embeddings through an attribute-enriched semantic graph.
HiCA~\cite{wang2026hierarchical} learns hierarchical prompts to transfer shared superclass knowledge and calibrates region predictions with visual context.
DetLH~\cite{huang2024openvocabulary} expands image-level labels through language hierarchies to regularize self-training.
HCC~\cite{Lee_2026_CVPR} selects pseudo labels by the consistency among category, superclass, and subclass predictions.
These methods act on the text classifier or on training labels, whereas the detector itself still treats categories as unrelated labels.

Beyond OVD, YOLO9000~\cite{redmon2017yolo9000} and DHCR~\cite{shin2020hierarchical} compute fine-grained probabilities as products of conditional probabilities along the hierarchy.
HiCLPL~\cite{zhang2022hierarchical} combines hierarchical contrastive learning with a probabilistic loss for few-shot detection and mitigates the errors propagated from parent classifiers.
BHCL~\cite{chen2026balanced} balances category contributions through prototype-based hierarchical contrastive learning for fine-grained detection in remote sensing images.
Hyp-OW~\cite{doan2024hyp} learns a class--superclass structure in hyperbolic space and relabels unmatched queries as unknown objects according to their hyperbolic distance to known classes.
BOUND~\cite{zhang2025beyond} couples each child's score with its parent's through a learnable per-child exponent to assign unknown objects to coarse categories.
Unlike the closed-set and open-world methods above, which operate on a fixed set of annotated categories, we study OVD, where the hierarchy has to transfer what is learned on base categories to novel categories specified by text only at test time.
\section{Proposed Method}
\label{sec:method}

\subsection{Overview}
\label{sec:overview}

\begin{figure*}[t]
  \centering
  \includegraphics[width=0.9\textwidth]{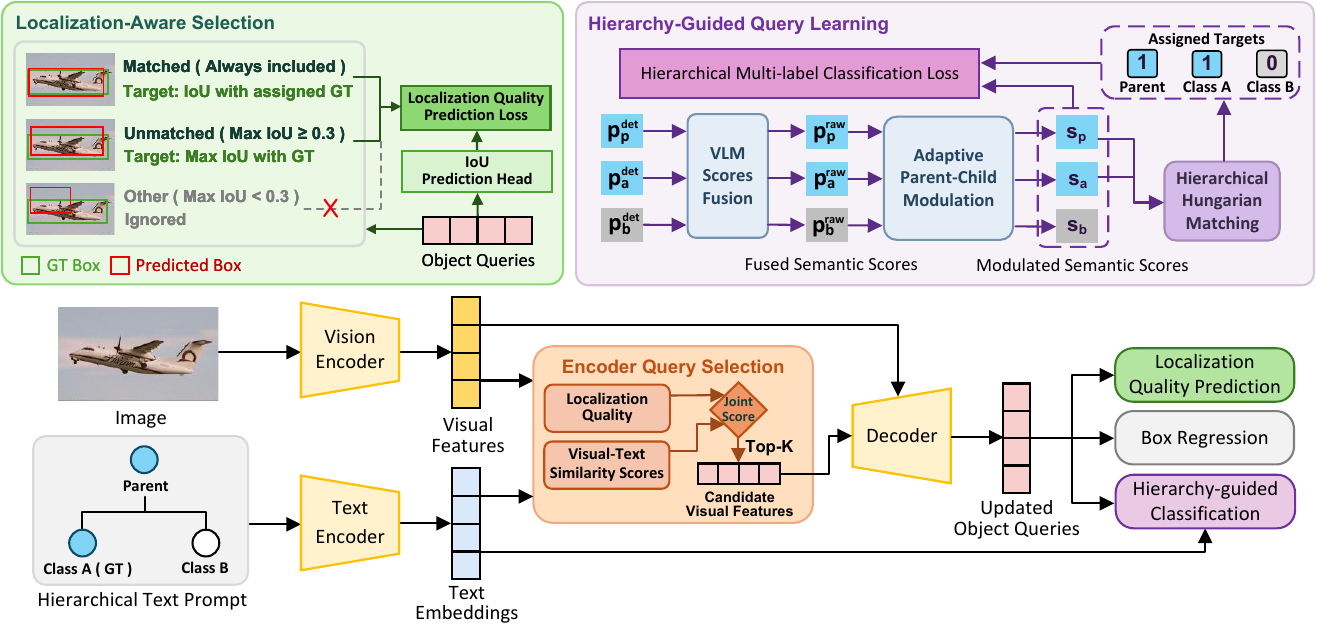}
  \caption{Architecture of the proposed method. Hierarchy-guided query learning (HQL) incorporates parent--child relations into query learning through adaptive score modulation and hierarchical multi-label classification supervision, supporting knowledge transfer through shared parents. Localization-aware selection (LAS) learns class-agnostic localization quality from queries shared with classification and localization, using curated targets to avoid suppressing unannotated novel objects. Hierarchical semantic scores and predicted IoU jointly guide encoder query selection and final detection ranking.}
  \label{fig:framework}
  \vspace{-15pt}
\end{figure*}

As shown in \cref{fig:framework}, the proposed method integrates hierarchy-guided query learning (HQL; \cref{sec:hql}) and localization-aware selection (LAS; \cref{sec:las}) into the Transformer-based OVD framework.

During training, the model encodes an image and a hierarchical text prompt into visual features and text embeddings, respectively. The prompt comprises fine-grained (L1) base-category names $\mathcal{C}_b$ and their coarse-grained (L0) parent names $\mathcal{C}_p$ shared with novel categories $\mathcal{C}_n$ ($\mathcal{C}_b\cap\mathcal{C}_n=\varnothing$). Object queries are initialized from the top-$K$ candidate visual features ranked by visual-text similarity scores. LAS adjusts these scores using predicted IoU as an estimate of localization quality, with IoU prediction trained using curated targets to avoid suppressing unannotated novel objects. The queries are then refined across decoder layers for classification and localization, with HQL guiding query learning through adaptive parent-child score modulation and hierarchical multi-label classification supervision.

At inference, the text prompt contains only shared parent categories for L0 evaluation, while L1 evaluation additionally includes both base and novel child categories. LAS further incorporates predicted IoU into the classification scores to rank final detections.

\subsection{Hierarchy-Guided Query Learning}
\label{sec:hql}

Hierarchy-Guided Query Learning (HQL) incorporates parent–child category relations into query learning to support knowledge transfer from base to novel categories through shared parents. It combines adaptive parent–child score modulation with hierarchical multi-label classification supervision.

Specifically, for each query, we compute its cosine similarities with hierarchical text embeddings, followed by sigmoid activation, to obtain detector probabilities $p^{\mathrm{det}}$ for L0 parent categories and L1 base child categories. To mitigate classification bias toward base categories, we incorporate a frozen VLM as an open-world semantic prior. The VLM computes cosine similarities between visual features pooled from the query's predicted box and hierarchical text embeddings adapted through a learnable projection, followed by separate softmax normalization over L0 and L1 categories to obtain VLM probabilities $p^{\mathrm{VLM}}$. The raw probabilities $p^{\mathrm{raw}}$ are obtained by fusing $p^{\mathrm{det}}$ and $p^{\mathrm{VLM}}$ through a weighted geometric mean:
\begin{equation}
p^{\mathrm{raw}} = \left(p^{\mathrm{det}}\right)^{\beta_1} \left(p^{\mathrm{VLM}}\right)^{\beta_2},
\label{eq:score-fusion}
\end{equation}
where $\beta_1$ and $\beta_2$ weight the detector and VLM probabilities, respectively, with $\beta_1,\beta_2\geq0$ and $\beta_1+\beta_2=1$.

Next, adaptive parent-child score modulation adjusts the raw probability of each L1 child category using the probability of its corresponding L0 parent to obtain the modulated probability. For each L1 category $c$ with parent $\pi(c)$, the modulated probability $s_c$ is computed as:
\begin{equation}
s_c = p_c^{\mathrm{raw}}\left(p_{\pi(c)}^{\mathrm{raw}}\right)^{\alpha_c},
\label{eq:parent-child}
\end{equation}
where $\alpha_c$ is a learnable exponent initialized to 1 that controls the influence of the corresponding L0 parent prediction on L1 child category $c$. Larger values strengthen this influence, while smaller values weaken it. For L0 parent categories, the modulated probabilities remain equal to their raw probabilities. Since novel categories are unseen during training, their modulation exponents cannot be learned directly. At inference, we assign them the mean of the exponents learned for all base categories.

The modulated probabilities are supervised by a hierarchical multi-label classification loss. Each object query matched to a ground-truth instance is assigned a multi-hot target, with positive entries for its L0 parent and L1 child categories and negative entries for all other categories, while unmatched queries receive all-zero targets. The hierarchical multi-label classification loss $\mathcal{L}_{\mathrm{hier}}$ is defined as:
\begin{equation}
\begin{split}
\mathcal{L}_{\mathrm{hier}} = \frac{1}{|\mathcal{Q}|}\sum_{i\in\mathcal{Q}}\Bigg[
& w_{L0}\!\!\sum_{c\in\mathcal{C}_p}\operatorname{FL}\!\left(s_c^{(i)},y_c^{(i)}\right)\\
& + w_{L1}\!\!\sum_{c\in\mathcal{C}_b}\operatorname{FL}\!\left(s_c^{(i)},y_c^{(i)}\right)\Bigg],
\end{split}
\label{eq:hier-loss}
\end{equation}
where $s_c^{(i)}$ and $y_c^{(i)}$ denote the modulated probability and binary target for query $i$ and category $c$, respectively. $\operatorname{FL}$ denotes the focal loss, $\mathcal{Q}$ is the index set of object queries, and $w_{L0}$ and $w_{L1}$ control the relative contributions of the L0 and L1 classification losses, respectively, with $w_{L0}+w_{L1}=1$. However, for a query matched to a ground-truth instance of L1 category $c^\ast$, negative supervision of incorrect siblings $c\neq c^\ast$ with $\pi(c)=\pi(c^\ast)$ can also suppress the correct parent prediction through score modulation. For these siblings, we instead compute $s_c=p_c^{\mathrm{raw}}[\operatorname{sg}(p_{\pi(c)}^{\mathrm{raw}})]^{\alpha_c}$, where $\operatorname{sg}$ blocks gradients through the parent probability.

\subsection{Localization-Aware Selection}
\label{sec:las}

Although HQL embeds hierarchical semantics in object queries, classification confidence alone does not directly measure localization quality. Localization-Aware Selection (LAS) learns class-agnostic IoU prediction using curated targets to avoid suppressing unannotated novel objects. The resulting IoU estimates are combined with classification scores to guide encoder query selection and final detection ranking.

At the encoder output and the last decoder layer, independent two-layer MLP heads with sigmoid activation predict class-agnostic IoU from the same queries used for classification and localization. All queries matched to base GT instances are included as training samples for the IoU prediction heads, with the IoU between the predicted and assigned GT boxes as the target. However, preliminary experiments suggest that using these samples alone may lead the heads to learn a shortcut: consistently predicting high IoU values to achieve a low loss without capturing differences in localization quality. We therefore also include unmatched queries whose predicted boxes have an IoU greater than 0.3 with any base GT box, using their maximum IoU with base GT boxes as the target. The localization-quality prediction loss $\mathcal{L}_{\mathrm{qual}}$ is defined as:
\begin{equation}
\mathcal{L}_{\mathrm{qual}} = \frac{1}{|\mathcal{Q}_{\mathrm{qual}}|}
\sum_{i\in\mathcal{Q}_{\mathrm{qual}}}
\operatorname{SmoothL1}\!\left(u^{(i)},t^{(i)}\right),
\label{eq:las-iou-loss}
\end{equation}
where $\mathcal{Q}_{\mathrm{qual}}$ is the index set of retained queries, and $u^{(i)}$ and $t^{(i)}$ denote the predicted and target IoU, respectively. Other queries, which may cover unannotated novel objects, are excluded from $\mathcal{L}_{\mathrm{qual}}$ rather than assigned zero IoU targets.

For encoder query selection, LAS combines each candidate visual feature's maximum sigmoid-activated visual-text similarity score $m^{(i)}$ with its predicted IoU:
\begin{equation}
v^{(i)} = \sqrt{m^{(i)}u_{\mathrm{enc}}^{(i)}}, \quad \mathcal{I}=\operatorname{TopK}_i\!\left(v^{(i)}\right),
\label{eq:las-query-selection}
\end{equation}
where $u_{\mathrm{enc}}^{(i)}$ denotes the predicted IoU at the encoder output and $\mathcal{I}$ is the index set of the top-$K$ candidates ranked by $v^{(i)}$. The selected visual features are used to initialize the object queries.

For final detection ranking at inference, LAS combines each object query's modulated probability $s_c^{(i)}$ from HQL with its predicted IoU:
\begin{equation}
S_c^{(i)} = \sqrt{s_c^{(i)}u_{\mathrm{dec}}^{(i)}},
\label{eq:las-detection-ranking}
\end{equation}
where $u_{\mathrm{dec}}^{(i)}$ denotes the predicted IoU at the last decoder layer. Detections are ranked by $S_c^{(i)}$, incorporating both classification confidence and localization quality.

The overall training objective is defined as:
\begin{equation}
\mathcal{L}_{\mathrm{total}} = \lambda_{\mathrm{hier}}\mathcal{L}_{\mathrm{hier}} + \lambda_{\mathrm{box}}\mathcal{L}_{\mathrm{box}} + \lambda_{\mathrm{qual}}\mathcal{L}_{\mathrm{qual}},
\label{eq:total-loss}
\end{equation}
where $\mathcal{L}_{\mathrm{hier}}$, $\mathcal{L}_{\mathrm{box}}$, and $\mathcal{L}_{\mathrm{qual}}$ denote the hierarchical multi-label classification loss, the bounding-box regression loss of the underlying detector, and the localization-quality prediction loss, respectively. The coefficients $\lambda_{\mathrm{hier}}$, $\lambda_{\mathrm{box}}$, and $\lambda_{\mathrm{qual}}$ are the corresponding loss weights.

\section{Experiments}
\label{sec:experiments}

\subsection{Datasets}

Experiments are conducted on FGVC-Aircraft~\cite{fgvc_aircraft} and FAIR1M v2~\cite{fair1m}, both of which provide hierarchical category annotations for each object. L0 and L1 denote coarse-grained parent and fine-grained child categories, respectively. L1 categories are divided into disjoint base and novel sets and the detector is trained using bounding-box annotations from base categories only. Each novel category shares its L0 parent with at least one base category. This setup allows us to evaluate detection at both semantic granularities and the transfer of shared parent knowledge from base to novel categories.

\textbf{FGVC-Aircraft} contains 100 aircraft variant categories (L1) organized into 70 families (L0). We divide the variants into 80 base and 20 novel categories. Each image contains a single prominent aircraft, so base and novel objects do not co-occur. The balanced category distribution and relatively simple scenes make FGVC-Aircraft suitable for studying knowledge transfer through shared parent categories, with limited effects from class imbalance and clutter. The training and validation sets are combined for training, and evaluation is performed on the test set.

\textbf{FAIR1M v2} comprises 34 fine-grained remote sensing categories (L1) grouped into five coarse-grained categories (L0). Given its long-tailed category distribution, we adopt a frequency-based split similar to the LVIS open-vocabulary setting~\cite{gu2022openvocabulary}. The 20\% least frequent categories form the novel set, resulting in 27 base and 7 novel categories. Overhead images in FAIR1M v2 contain multiple objects, often small, densely arranged, and at varying orientations. Base and novel objects can coexist in training images. Since test annotations are unavailable, the training and validation sets are used for training and evaluation, respectively.

\subsection{Metrics}

Following the MS COCO protocol~\cite{coco}, we report AP and AR averaged over IoU thresholds from 0.50 to 0.95 in steps of 0.05. Both metrics are evaluated separately on the base and novel splits at L0 and L1, with their harmonic means (HM) denoted by $\overline{\text{AP}}$ and $\overline{\text{AR}}$, respectively.

The base/novel split is defined by L1 categories, while L0 parent categories are shared across the two splits. When base and novel objects appear in the same image but are evaluated in separate splits, correct L0 detections of objects from the other split have no matching GT and are counted as false positives by standard COCO AP. We therefore adopt \textbf{split-aware AP}, which first matches predictions to GT boxes in the evaluated split and then ignores unmatched predictions whose IoU with any GT box from the other split meets or exceeds the current evaluation threshold.

\subsection{Implementation Details}

\begin{table*}[t]
\centering
\caption{Comparison with state-of-the-art OVD methods on FGVC-Aircraft under zero-shot and fine-tuned settings. Results are reported as AP / AR for the base and novel splits at L0 and L1. HM denotes the harmonic mean across the two splits. \textbf{Bold} and \underline{underlined} AP values indicate the best and second-best results in each column, respectively, with ties marked equally.}
\label{tab:sota_fgvc}
\small
\setlength{\tabcolsep}{6pt}
\renewcommand{\arraystretch}{1.08}
\begin{tabular}{@{}cccccccc@{}}
\toprule
\multirow{2}{*}{Setting} & \multirow{2}{*}{Detector} & \multicolumn{3}{c}{L0} & \multicolumn{3}{c}{L1} \\
\cmidrule(lr){3-5}\cmidrule(lr){6-8}
& & Base & Novel & HM & Base & Novel & HM \\
\midrule
\multirow{7}{*}{Zero-Shot} & Detic & 2.3 / 94.2 & 1.4 / 95.8 & 1.7 / 95.0 & 0.9 / 61.1 & 0.3 / 55.1 & 0.5 / 57.9 \\
  & SHiNe & 2.1 / 90.2 & 1.3 / 94.8 & 1.6 / 92.4 & 1.8 / 86.3 & 0.9 / 91.8 & 1.2 / 89.0 \\
  & GraSecon & 1.3 / 87.2 & 0.6 / 91.2 & 0.8 / 89.2 & 1.1 / 81.2 & 0.5 / 85.4 & 0.7 / 83.2 \\
  & HCC & 0.5 / 16.1 & 0.3 / 10.6 & 0.4 / 12.8 & 0.4 / 16.8 & 0.1 / 1.8 & 0.2 / 3.3 \\
  & OV-DINO & 0.2 / 35.7 & 0.2 / 32.9 & 0.2 / 34.2 & 0.4 / 27.2 & 0.3 / 40.2 & 0.3 / 32.4 \\
  & Grounding DINO & 0.3 / 47.5 & 0.3 / 34.8 & 0.3 / 40.2 & 0.2 / 26.6 & 0.2 / 37.6 & 0.2 / 31.2 \\
  & GUIDED & 2.8 / 16.2 & 2.7 / 16.5 & 2.7 / 16.3 & 8.9 / 25.3 & 5.1 / 22.1 & 6.5 / 23.6 \\
\midrule
\multirow{9}{*}{Fine-Tuned} & Detic & 78.5 / 98.7 & 53.0 / 99.3 & 63.3 / 99.0 & 76.5 / 98.7 & 30.9 / 99.3 & 44.0 / 99.0 \\
  & SHiNe & 80.6 / 98.8 & 58.4 / 99.3 & 67.7 / 99.0 & 71.0 / 98.8 & 28.8 / 99.3 & 41.0 / 99.0 \\
  & GraSecon & 85.9 / 98.8 & 65.5 / 99.2 & 74.3 / 99.0 & 73.0 / 98.8 & 27.5 / 99.2 & 40.0 / 99.0 \\
  & HCC & 85.1 / 98.2 & 67.5 / 95.8 & 75.3 / 97.0 & 75.5 / 98.2 & 35.3 / 97.4 & 48.1 / 97.8 \\
  & OV-DINO & 47.8 / 98.5 & 14.9 / 97.7 & 22.7 / 98.1 & 78.8 / 98.7 & 24.3 / 98.7 & 37.1 / 98.7 \\
\cmidrule(l){2-8}
  & Grounding DINO & 20.0 / 98.9 & 4.3 / 99.3 & 7.1 / 99.1 & 49.2 / 99.0 & 3.5 / 99.4 & 6.5 / 99.2 \\
  & + \textbf{Proposed Method} & \underline{88.7} / 99.3 & \underline{80.6} / 99.3 & \underline{84.5} / 99.3 & 77.1 / 99.3 & 37.9 / 99.2 & 50.8 / 99.2 \\
\cmidrule(l){2-8}
  & GUIDED & 86.5 / 99.0 & 67.5 / 99.0 & 75.8 / 99.0 & \textbf{82.7} / 99.1 & \underline{38.1} / 98.5 & \underline{52.2} / 98.8 \\
  & + \textbf{Proposed Method} & \textbf{92.3} / 99.4 & \textbf{83.2} / 99.3 & \textbf{87.5} / 99.3 & \underline{81.4} / 99.4 & \textbf{40.2} / 98.9 & \textbf{53.8} / 99.1 \\
\bottomrule
\end{tabular}
\end{table*}

Two Transformer-based OVD methods, Grounding DINO~\cite{liu2024grounding} and GUIDED~\cite{li2025guided}, are adopted as baselines. Both are fine-tuned from their pretrained weights for 12 epochs on each dataset. During fine-tuning, the BERT-base text encoder in Grounding DINO and the OpenCLIP ConvNeXt-Large image and text encoders in GUIDED remain frozen. Hyperparameters largely follow the original codebases, with the learning rate increased to $2\times10^{-4}$. Based on the ablation results, the level weight $w_{L0}$ and $w_{L1}$ in the hierarchical multi-label classification loss are set to 0.25 and 0.75, respectively, for both datasets. Predicted IoU is incorporated into encoder query selection after a warmup of 1 epoch. For VLM classification score fusion, the detector and VLM classification scores are assigned exponents of $\beta_1=0.4$ and $\beta_2=0.6$, respectively. All experiments are conducted on 4 NVIDIA RTX 4090 GPUs.

\subsection{Comparison with State-of-the-Art Methods}

The proposed method is compared with three groups of OVD methods: the two-stage detector Detic~\cite{zhou2022detecting}; Transformer-based detectors OV-DINO~\cite{wang2024ov}, Grounding DINO~\cite{liu2024grounding}, and GUIDED~\cite{li2025guided}; and hierarchy-aware methods SHiNe~\cite{liu2024shine}, GraSecon~\cite{xu2025addressing}, and HCC~\cite{Lee_2026_CVPR}. The three hierarchy-aware methods use Detic as the underlying detector, following their original implementations. Results are reported under zero-shot and fine-tuned settings, with the proposed method applied to Grounding DINO and GUIDED.

\textbf{Comparison on FGVC-Aircraft.} Since all compared methods achieve high recall after fine-tuning, the comparison focuses on AP. As shown in \cref{tab:sota_fgvc}, Grounding DINO equipped with the proposed method outperforms HCC, the previous state-of-the-art hierarchy-aware method, by 9.2 and 2.7 points in L0 and L1 $\overline{\text{AP}}$, respectively. AP improves for base categories at L0 and L1, with even larger gains for novel categories. Specifically, novel AP increases from 67.5 to 80.6 at L0 and from 35.3 to 37.9 at L1. The larger gain at L0 suggests that shared parent knowledge learned from base categories transfers effectively to novel categories. When equipped with the proposed method, GUIDED achieves L0 and L1 $\overline{\text{AP}}$ of 87.5 and 53.8, respectively, establishing a new state of the art.

\begin{table*}[t]
\centering
\caption{Comparison with state-of-the-art OVD methods on FAIR1M v2 under zero-shot and fine-tuned settings. Results are reported as AP / AR for the base and novel splits at L0 and L1. HM denotes the harmonic mean across the two splits. \textbf{Bold} and \underline{underlined} values indicate the best and second-best results in each column, respectively, with ties marked equally.}
\label{tab:sota_fair1m}
\small
\setlength{\tabcolsep}{6pt}
\renewcommand{\arraystretch}{1.08}
\begin{tabular}{@{}cccccccc@{}}
\toprule
\multirow{2}{*}{Setting} & \multirow{2}{*}{Detector} & \multicolumn{3}{c}{L0} & \multicolumn{3}{c}{L1} \\
\cmidrule(lr){3-5}\cmidrule(lr){6-8}
& & Base & Novel & HM & Base & Novel & HM \\
\midrule
\multirow{7}{*}{Zero-Shot} & Detic & 3.1 / 15.4 & 0.5 / 21.9 & 0.9 / 18.1 & 0.4 / 11.9 & 0.3 / 14.0 & 0.3 / 12.9 \\
  & SHiNe & 2.9 / 15.3 & 1.1 / 22.6 & 1.6 / 18.2 & 0.6 / 13.0 & 0.3 / 18.1 & 0.4 / 15.1 \\
  & GraSecon & 2.7 / 15.2 & 1.1 / 22.6 & 1.6 / 18.2 & 0.7 / 13.5 & 0.3 / 17.7 & 0.4 / 15.3 \\
  & HCC & 2.9 / 14.3 & 0.6 / 19.8 & 1.0 / 16.6 & 0.2 / 7.8 & 0.1 / 6.6 & 0.1 / 7.2 \\
  & OV-DINO & 3.0 / 17.5 & 0.5 / 29.6 & 0.9 / 22.0 & 0.3 / 8.4 & 0.0 / 11.6 & 0.0 / 9.7 \\
  & Grounding DINO & 4.2 / 22.5 & 0.9 / 35.2 & 1.5 / 27.5 & 0.5 / 15.3 & 0.3 / 19.3 & 0.4 / 17.1 \\
  & GUIDED & 3.0 / 10.5 & 0.5 / 9.0 & 0.9 / 9.7 & 1.3 / 11.2 & \textbf{1.7} / 9.6 & 1.5 / 10.3 \\
\midrule
\multirow{9}{*}{Fine-Tuned} & Detic & 24.6 / 62.9 & 1.0 / 56.7 & 1.9 / 59.6 & \underline{35.5} / 65.0 & 0.5 / 48.8 & 1.0 / 55.7 \\
  & SHiNe & 31.0 / 62.8 & 2.2 / 55.5 & 4.1 / 58.9 & 33.5 / 64.6 & 0.6 / 51.2 & 1.2 / 57.1 \\
  & GraSecon & 38.4 / 63.3 & 2.6 / 56.6 & 4.9 / 59.8 & 34.6 / 64.9 & 0.6 / 48.9 & 1.2 / 55.8 \\
  & HCC & 49.6 / 63.1 & 2.9 / 55.3 & 5.5 / 58.9 & 32.4 / 56.3 & 0.3 / 23.3 & 0.6 / 33.0 \\
  & OV-DINO & 29.6 / 63.4 & 5.3 / 58.5 & 9.0 / 60.9 & \underline{35.5} / \textbf{68.5} & 0.8 / \underline{52.2} & 1.6 / \textbf{59.2} \\
\cmidrule(l){2-8}
  & Grounding DINO & 33.4 / 62.4 & 4.9 / 56.8 & 8.5 / 59.5 & \textbf{36.2} / 67.6 & 0.8 / 49.3 & 1.6 / 57.0 \\
  & + \textbf{Proposed Method} & \underline{49.8} / \textbf{69.8} & \textbf{7.3} / \textbf{66.0} & \textbf{12.7} / \textbf{67.9} & 35.2 / \underline{67.9} & \underline{1.5} / \textbf{52.3} & \textbf{2.9} / \underline{59.1} \\
\cmidrule(l){2-8}
  & GUIDED & 22.3 / 61.7 & 1.4 / 57.3 & 2.6 / 59.4 & 33.5 / 66.8 & 0.9 / 45.8 & 1.8 / 54.3 \\
  & + \textbf{Proposed Method} & \textbf{52.2} / \underline{68.4} & \underline{5.6} / \underline{64.9} & \underline{10.1} / \underline{66.6} & 33.1 / 66.7 & 1.0 / 46.5 & \underline{1.9} / 54.8 \\
\bottomrule
\end{tabular}
\vspace{-5pt}
\end{table*}

\textbf{Comparison on FAIR1M v2.} FAIR1M v2 poses greater challenges due to small, densely arranged objects at varying orientations, a long-tailed category distribution, and unannotated novel objects in training images. As shown in \cref{tab:sota_fair1m}, Grounding DINO equipped with the proposed method outperforms HCC at L0 and GraSecon at L1, improving $\overline{\text{AP}}$ by 7.2 and 1.7 points, respectively. AP improves on base and novel categories at both levels, accompanied by novel AR gains of 10.7 and 3.4 points at L0 and L1, respectively. The larger gains in novel AP and AR at L0 suggest that shared parent knowledge helps identify novel objects despite the difficulty of distinguishing visually similar fine-grained categories. With the proposed method applied to both detectors, GUIDED achieves higher base L0 AP but lower novel L0 AP than Grounding DINO (5.6 versus 7.3). These results indicate that a larger vision-language backbone may offer limited benefits for transferring knowledge from base to novel categories through shared parents on this challenging dataset. The proposed method with Grounding DINO achieves the best L0 $\overline{\text{AP}}$, L1 $\overline{\text{AP}}$, and L0 $\overline{\text{AR}}$ of 12.7, 2.9, and 67.9, respectively.

\subsection{Ablation Study}
\label{sub_sec:ablation_study}

\begin{table*}[t]
\centering
\caption{Ablation study of individual components on FGVC-Aircraft and FAIR1M v2 using Grounding DINO. HCls, HQL, LAS, and VLM denote hierarchical multi-label classification loss, hierarchy-guided query learning, localization-aware selection, and vision-language model classification score fusion, respectively. Results are reported as AP / AR for the base and novel splits at L0 and L1, with HM denoting the harmonic mean across the two splits. \textbf{Bold} values indicate the best results within each dataset.}
\label{tab:abla_comp}
\small
\setlength{\tabcolsep}{5pt}
\renewcommand{\arraystretch}{1.08}
\begin{tabular}{@{}clcccccc@{}}
\toprule
\multirow{2}{*}{Dataset} & \multirow{2}{*}{Configuration} & \multicolumn{3}{c}{L0} & \multicolumn{3}{c}{L1} \\
\cmidrule(lr){3-5}\cmidrule(lr){6-8}
& & Base & Novel & HM & Base & Novel & HM \\
\midrule
\multirow{5}{*}{FGVC-Aircraft} & Grounding DINO & 20.0 / 98.9 & 4.3 / 99.3 & 7.1 / 99.1 & 49.2 / 99.0 & 3.5 / 99.4 & 6.5 / 99.2 \\
  & + HCls & 42.8 / 98.9 & 27.7 / 99.4 & 33.6 / 99.1 & 44.2 / 98.9 & 4.9 / 98.0 & 8.8 / 98.4 \\
  & + HQL & 53.9 / 98.9 & 53.3 / 99.4 & 53.6 / 99.1 & 42.6 / 98.9 & 13.7 / 99.5 & 20.7 / 99.2 \\
  & + LAS & 55.2 / 99.0 & 53.1 / 99.4 & 54.1 / 99.2 & 47.9 / 99.0 & 14.8 / 99.4 & 22.6 / 99.2 \\
  & + VLM (Full Method) & \textbf{88.7} / 99.3 & \textbf{80.6} / 99.3 & \textbf{84.5} / 99.3 & \textbf{77.1} / 99.3 & \textbf{37.9} / 99.2 & \textbf{50.8} / 99.2 \\
\midrule
\multirow{5}{*}{FAIR1M v2} & Grounding DINO & 33.4 / 62.4 & 4.9 / 56.8 & 8.5 / 59.5 & 36.2 / 67.6 & 0.8 / 49.3 & 1.6 / 57.0 \\
  & + HCls & 46.6 / 66.4 & 6.7 / 63.6 & 11.7 / 65.0 & 35.7 / 65.9 & 1.0 / \textbf{55.7} & 1.9 / \textbf{60.4} \\
  & + HQL & 49.1 / 67.5 & 5.8 / 63.8 & 10.4 / 65.6 & 36.5 / 67.2 & 0.8 / 48.7 & 1.6 / 56.5 \\
  & + LAS & \textbf{49.8} / 68.4 & 6.8 / 61.2 & 12.0 / 64.6 & \textbf{36.9} / 67.8 & 0.8 / 53.4 & 1.6 / 59.7 \\
  & + VLM (Full Method) & \textbf{49.8} / \textbf{69.8} & \textbf{7.3} / \textbf{66.0} & \textbf{12.7} / \textbf{67.9} & 35.2 / \textbf{67.9} & \textbf{1.5} / 52.3 & \textbf{2.9} / 59.1 \\
\bottomrule
\end{tabular}
\vspace{-10pt}
\end{table*}

\textbf{Effectiveness of individual components.} Using Grounding DINO~\cite{liu2024grounding}, we evaluate the contribution of each component on FGVC-Aircraft and FAIR1M v2, as reported in \cref{tab:abla_comp}. On FGVC-Aircraft, the hierarchical multi-label classification loss (HCls) improves L0 and L1 $\overline{\text{AP}}$ by 26.5 and 2.3 points, respectively. Introducing hierarchy-guided query learning (HQL) adds 20.0 points to L0 $\overline{\text{AP}}$ and 11.9 points to L1 $\overline{\text{AP}}$. The L1 result highlights the benefit of using parent confidence to refine child predictions. Localization-aware selection (LAS) incorporates predicted IoU into encoder query selection and final detection ranking, increasing L0 and L1 $\overline{\text{AP}}$ by 0.5 and 1.9 points, respectively. This supports the joint use of semantic relevance and localization quality in object search. Finally, classification score fusion with a vision-language model (VLM) raises L0 and L1 $\overline{\text{AP}}$ to 84.5 and 50.8, respectively.

On FAIR1M v2, overall detection performance improves as the components are added. The full method improves $\overline{\text{AP}}$ / $\overline{\text{AR}}$ over the baseline by 4.2 / 8.4 points at L0 and 1.3 / 2.1 points at L1.

\begin{table}[t]
\centering
\caption{Ablation of novel-category exponents on FAIR1M v2. Fixed 1 and Fixed 0 use exponents of 1 and 0, respectively. Sibling Mean uses the mean learned exponent of base categories sharing the novel category's parent, while All Mean uses the mean across all base categories. Results are reported as AP / AR for the base and novel splits at L1, with HM computed as the harmonic mean of the displayed base and novel values.}
\label{tab:abla_novel_exp}
\small
\setlength{\tabcolsep}{3pt}
\renewcommand{\arraystretch}{1.08}
\begin{tabular}{@{}lccc@{}}
\toprule
Configuration & Base & Novel & HM \\
\midrule
Fixed 1 & \textbf{36.5} / \textbf{67.3} & \textbf{0.8} / 47.3 & \textbf{1.6} / 55.6 \\
Fixed 0 & 33.9 / 54.2 & 0.3 / 43.7 & 0.6 / 48.4 \\
Sibling Mean & \textbf{36.5} / 67.2 & \textbf{0.8} / \textbf{48.7} & \textbf{1.6} / \textbf{56.5} \\
\textbf{All Mean} & \textbf{36.5} / 67.2 & \textbf{0.8} / \textbf{48.7} & \textbf{1.6} / \textbf{56.5} \\
\bottomrule
\end{tabular}
\vspace{-5pt}
\end{table}

\textbf{Inference-time exponents for novel categories.} For each child category, a learnable exponent controls how strongly the parent probability influences the child prediction. Since novel categories are unseen during training, their exponents cannot be learned directly. At inference, we therefore assign them the mean of the exponents learned for all base categories (All Mean). We evaluate this default at L1 on FAIR1M v2 against three alternatives: fixing the exponents to 1 (Fixed 1) or 0 (Fixed 0), or averaging only over base categories sharing the same parent as each novel category (Sibling Mean). All settings use the same Grounding DINO checkpoint without LAS or VLM classification score fusion; only novel-category exponents are changed at inference. As shown in \cref{tab:abla_novel_exp}, Fixed 1, Sibling Mean, and All Mean yield similar results, with the latter two improving L1 $\overline{\text{AR}}$ by 0.9 points over Fixed 1. In contrast, Fixed 0 removes the influence of parent predictions and substantially degrades performance, highlighting the importance of retaining parent guidance for novel-category predictions.

\begin{table}[t]
\centering
\caption{Explicit hierarchical semantic modeling improves novel-object recall at L1 on FAIR1M v2. The Grounding DINO baseline and the proposed method use the same hierarchical text prompts containing L0 parent and L1 child category names. AR is reported with a budget of 300 predictions per image.}
\label{tab:recall_fair1m}
\small
\setlength{\tabcolsep}{5pt}
\renewcommand{\arraystretch}{1.08}
\begin{tabular}{@{}lcc@{}}
\toprule
Method & Base AR & Novel AR \\
\midrule
Baseline with Hier. Prompt & 67.5 & 48.6 \\
+ \textbf{Proposed Method} & \textbf{67.8} & \textbf{53.4} \\
\bottomrule
\end{tabular}
\vspace{-15pt}
\end{table}

\textbf{Improving novel-object recall through shared parent knowledge.} To verify whether HQL and LAS facilitate knowledge transfer from base to novel categories through shared parents, we compare the proposed method against the Grounding DINO baseline at L1 on FAIR1M v2. Both use the same hierarchical text prompts containing L0 and L1 category names. As shown in \cref{tab:recall_fair1m}, base AR changes only slightly from 67.5 to 67.8, whereas novel AR increases from 48.6 to 53.4. This improvement suggests that explicit hierarchical semantic modeling helps transfer shared parent knowledge from base to novel categories, enabling more novel objects to be recalled.

\begin{figure}[t]
\begin{minipage}{\columnwidth}
\centering
\begingroup
\setlength{\tabcolsep}{1pt}
\renewcommand{\arraystretch}{1.0}
\begin{tabular}{@{}ccc@{}}
\scriptsize $\tau=0.6$ & \scriptsize $\tau=0.7$ & \scriptsize $\tau=0.8$ \\
\includegraphics[width=0.326\columnwidth]{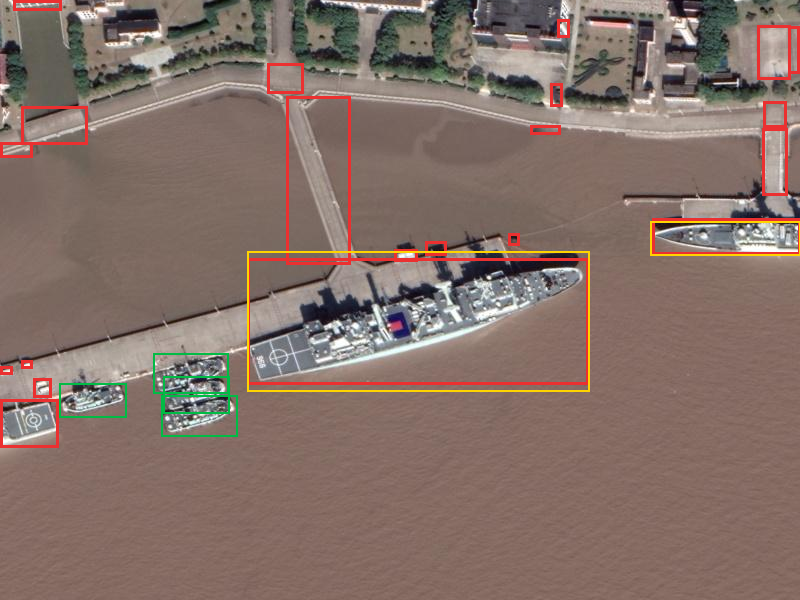} &
\includegraphics[width=0.326\columnwidth]{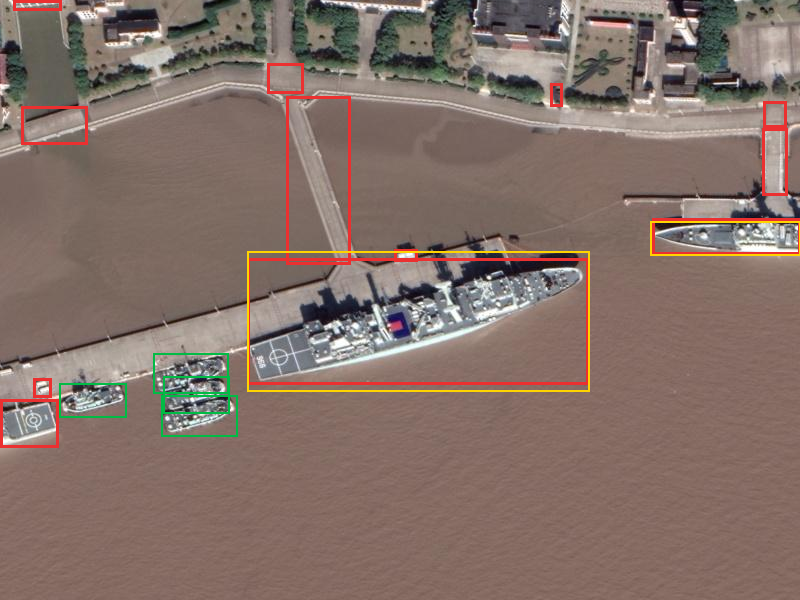} &
\includegraphics[width=0.326\columnwidth]{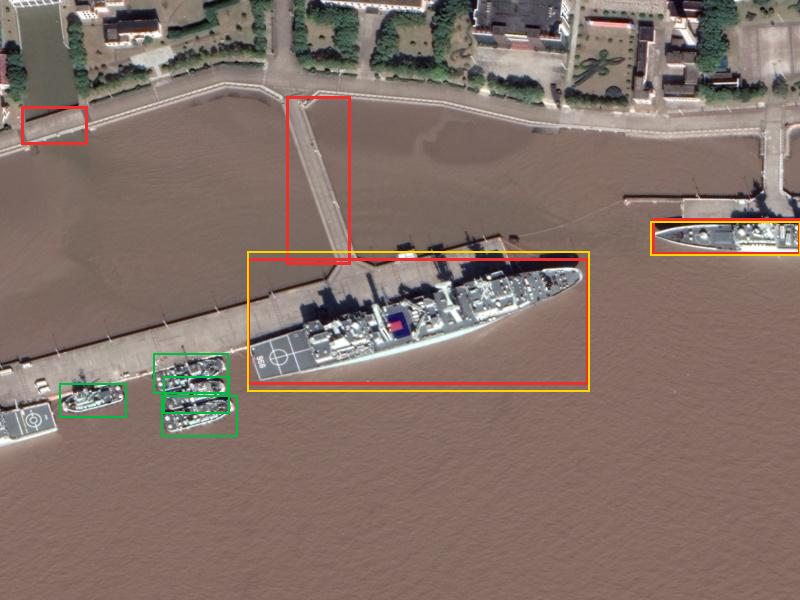} \\[2pt]
\includegraphics[width=0.326\columnwidth]{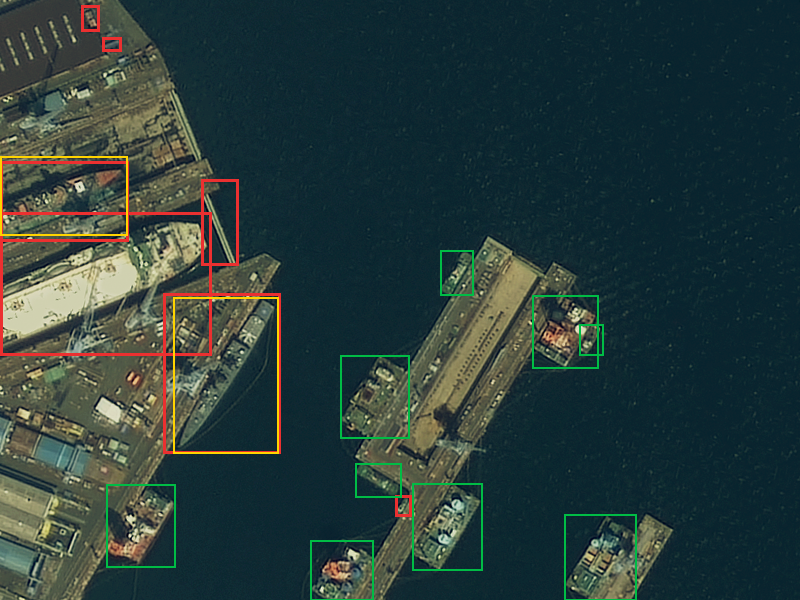} &
\includegraphics[width=0.326\columnwidth]{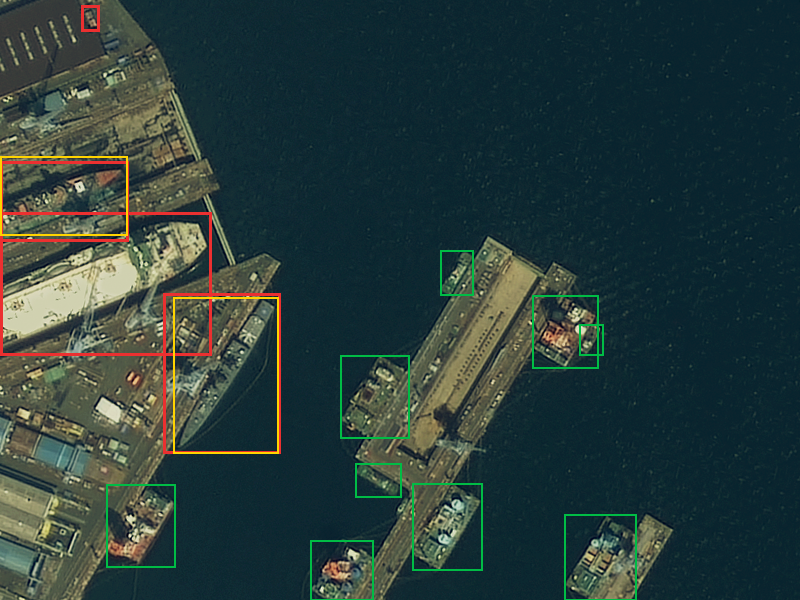} &
\includegraphics[width=0.326\columnwidth]{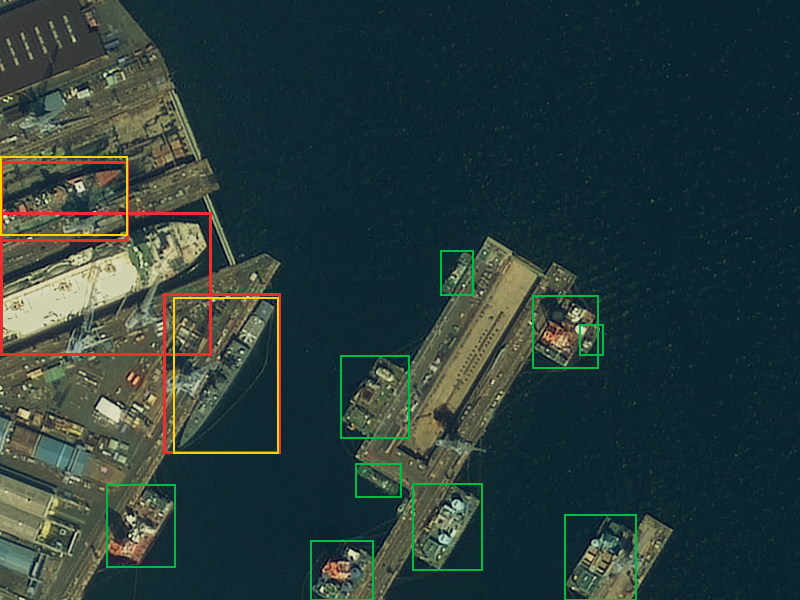}
\end{tabular}
\par\vspace{2pt}
{\scriptsize
\textcolor[RGB]{0,200,83}{\rule{8pt}{1.2pt}}~Base GT\quad
\textcolor[RGB]{255,193,7}{\rule{8pt}{1.2pt}}~Novel GT\quad
\textcolor[RGB]{255,70,70}{\rule{8pt}{1.2pt}}~Predictions}\par
\endgroup
\caption{Predictions on FAIR1M v2 training images at different predicted-IoU thresholds. Green, yellow, and red boxes denote base GT, novel GT, and retained predictions, respectively. Increasing $\tau$ from 0.6 to 0.8 suppresses background detections while retaining novel objects.}
\label{fig:abla_pseudo_candidates}
\end{minipage}
\vspace{-15pt}
\end{figure}

\textbf{Potential for pseudo-label candidate generation.} We examine whether the IoU prediction head learned from base objects can help discover unannotated novel objects in FAIR1M v2 training images. Using the IoU prediction head at the final decoder layer, we retain boxes with predicted IoU above $\tau$, remove any box whose IoU with at least one base GT box is 0.3 or higher, and apply class-agnostic NMS with an IoU threshold of 0.5. As illustrated in \cref{fig:abla_pseudo_candidates}, increasing $\tau$ suppresses background detections while retaining boxes covering novel objects, suggesting that the learned localization quality extends beyond annotated base categories. Some background detections remain at $\tau=0.8$. Higher thresholds also remove the novel-object detections in these examples, so only results up to $\tau=0.8$ are shown. These observations suggest that LAS could provide a promising starting point for future work on pseudo-label candidate generation.

\section{Conclusion}
\label{sec:conclusion}
In this paper, we propose a novel approach that improves open-vocabulary object detection across semantic levels by integrating category hierarchies into query learning and localization quality into query selection and ranking.
Our method addresses the lack of parent--child modeling in query classification and the mismatch between category scores and localization quality through two key components, HQL and LAS.
The former supervises queries at both the parent and child levels and adaptively modulates child scores by parent scores, while the latter learns class-agnostic IoU from positive regions only, without assigning zero quality to unmatched queries that may cover unannotated novel objects.
Experiments on FGVC-Aircraft and FAIR1M-v2 demonstrate the effectiveness of our method across two different OVD architectures. Among the compared methods, our approach achieves the best overall balance between base and novel categories at both semantic levels.
Since fine-grained recognition of novel categories in dense scenes remains challenging, future work will explore using the learned localization quality to identify unannotated novel objects for pseudo-labeling.
{
    \small
    \bibliographystyle{ieeenat_fullname}
    \bibliography{main}
}

\clearpage
\appendix
\setcounter{figure}{0}
\setcounter{table}{0}
\renewcommand{\thefigure}{S\arabic{figure}}
\renewcommand{\thetable}{S\arabic{table}}
\microtypesetup{activate=true}
\setlength{\intextsep}{6pt plus 1pt minus 1pt}
\setcounter{topnumber}{4}
\setcounter{bottomnumber}{3}
\setcounter{totalnumber}{5}
\setlength{\textfloatsep}{7pt plus 1pt minus 1pt}
\setlength{\floatsep}{6pt plus 1pt minus 1pt}
\renewcommand{\topfraction}{0.98}
\renewcommand{\bottomfraction}{0.98}
\renewcommand{\textfraction}{0.02}

\section*{Appendix}
\raggedbottom

\section{Dataset Hierarchies, Splits, and Statistics}

\subsection{Category Hierarchies and Base/Novel Splits}

\begin{figure}[!b]
\captionsetup{position=bottom,skip=5pt}\centering
\includegraphics[page=1,pagebox=cropbox,width=.82\columnwidth]{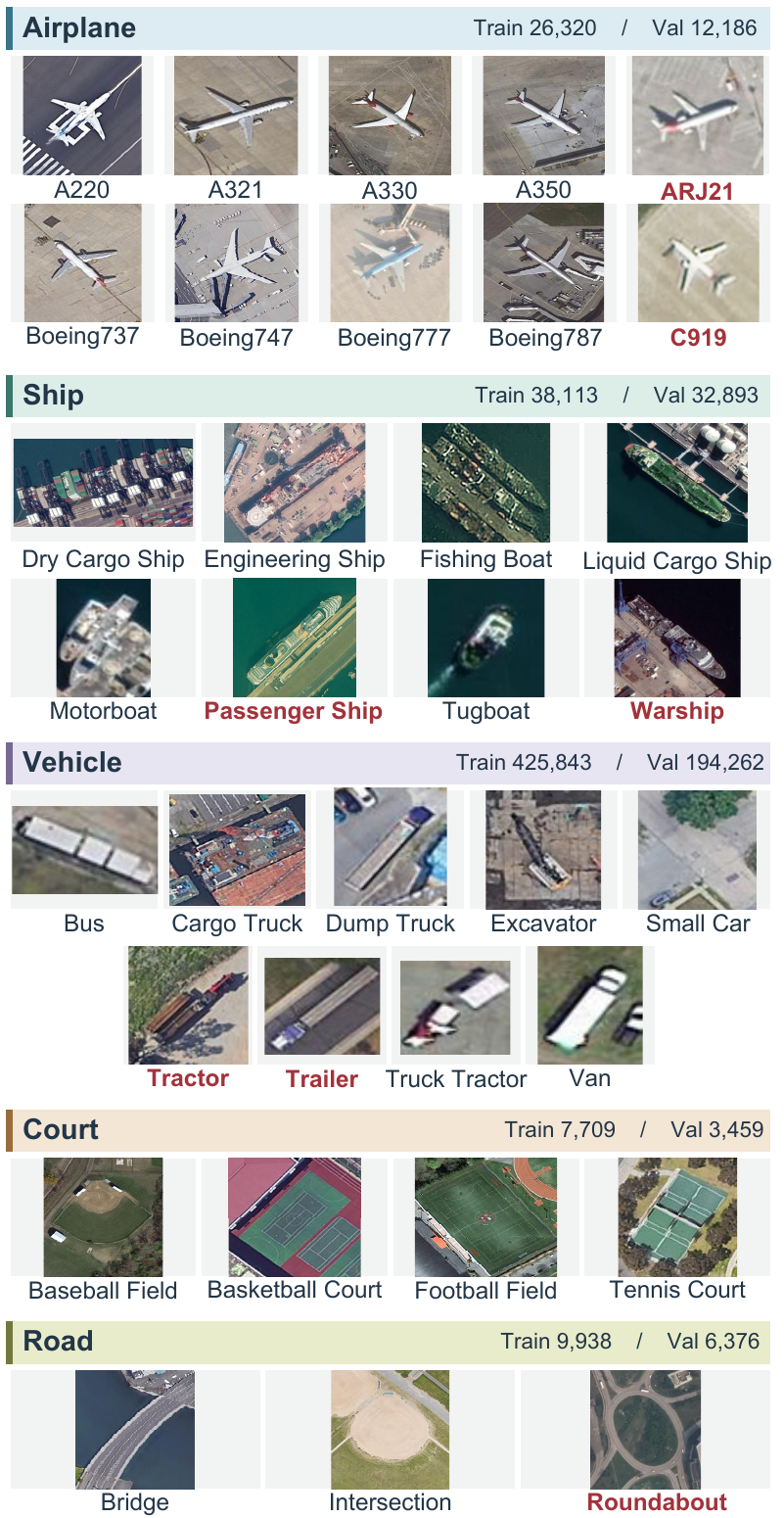}
\caption{\textbf{Category hierarchy and base/novel split of FAIR1M v2.} The hierarchy contains 5 coarse-grained parent categories (\(L_0\)) and 34 fine-grained categories (\(L_1\)), excluding \textquotedblleft{}other\textquotedblright{} classes. \textcolor[HTML]{A3313A}{\textbf{Red bold labels}} denote the 7 novel categories, and the remaining 27 black labels denote the base categories. For each parent category, Train counts only base-class boxes used for training, while Val counts both base- and novel-class boxes used for evaluation.}
\label{fig:split-1}
\end{figure}

\begin{figure}[!b]
\captionsetup{position=bottom,skip=5pt}\centering
\includegraphics[page=2,pagebox=cropbox,width=.92\columnwidth]{supplement/figures/dataset-hierarchies.pdf}
\caption{\textbf{Category hierarchy and base/novel split of FGVC-Aircraft.} The hierarchy contains 70 aircraft families (\(L_0\)) and 100 aircraft variants (\(L_1\)). \textcolor[HTML]{A3313A}{\textbf{Red bold labels}} denote the 20 novel variants, and the remaining 80 black labels denote the base variants. Novel-variant annotations are excluded from training and used only for test-set evaluation.}
\label{fig:split-2}
\end{figure}

\looseness=-1 We adopt a two-level category hierarchy (\(L_0\) parent and \(L_1\) fine-grained child) on both benchmarks. Specifically, FAIR1M v2 is natively annotated with two semantic levels. FGVC-Aircraft provides a three-level taxonomy comprising manufacturer, aircraft family, and aircraft variant; we retain the last two levels (family as \(L_0\) and variant as \(L_1\)) for two reasons: (1) an unseen fine-grained object can still be localized with the guidance of its known parent category, and (2) aircraft families and variants share clear visual commonality, whereas manufacturers reflect brand groupings rather than shared visual appearance. In both datasets, the base/novel split is defined at the fine-grained leaf level (\(L_1\)), and every novel category shares its \(L_0\) parent with at least one base category so that parent-level knowledge learned from base classes can transfer to novel classes.

\looseness=-1 Figs.~\ref{fig:split-1} and~\ref{fig:split-2} illustrate the complete hierarchies and base/novel splits for the two datasets. For FAIR1M v2, excluding the unspecific \textquotedblleft{}other\textquotedblright{} categories leaves 34 fine-grained categories (\(L_1\)) grouped under 5 parent categories (\(L_0\)): Airplane (8 base, 2 novel), Court (4 base, 0 novel), Road (2 base, 1 novel), Ship (6 base, 2 novel), and Vehicle (7 base, 2 novel). Following the frequency-based protocol, the 7 lowest-frequency fine-grained categories form the novel split, while the remaining 27 form the base split.

\looseness=-1 For FGVC-Aircraft, 100 aircraft variants (\(L_1\)) are organized into 70 aircraft families (\(L_0\)). We select 20 novel variants exclusively from families containing multiple variants so that every novel variant has at least one base sibling under the same family, leaving the remaining 80 variants as the base split.

\subsection{Dataset Statistics and Training Filtering}

\looseness=-1 Table~\ref{tab:stats} summarizes the image and bounding-box instance counts across training and evaluation splits. During training, all novel-category annotations are removed, and images without base-category annotations are skipped. Consequently, the effective training sets contain 31,439 images (507,923 base instances) for FAIR1M v2 and 5,337 images (5,337 base instances) for FGVC-Aircraft. In FAIR1M v2, because multiple objects co-occur within the same aerial image, the 31,439 retained training images still contain unannotated novel-category objects.

\noindent\begin{minipage}{\columnwidth}
  \vspace*{3pt}
\captionsetup{type=table,position=top,skip=6pt}
\centering

\caption{\textbf{Image and bounding-box instance statistics across dataset splits.} \textquotedblleft{}Train (Base-Filtered)\textquotedblright{} denotes the actual training subset after removing novel annotations and images without base objects.}
\label{tab:stats}
\fontsize{7.5}{8.5}\selectfont
\setlength{\tabcolsep}{1.4pt}
\renewcommand{\arraystretch}{1.03}
\begin{tabular*}{\linewidth}{@{\extracolsep{\fill}}lrrrr@{}}
\toprule
\textbf{Dataset / Split} & \textbf{Images} & \shortstack[r]{\textbf{Base}\\\textbf{Boxes}} & \shortstack[r]{\textbf{Novel}\\\textbf{Boxes}} & \shortstack[r]{\textbf{Total}\\\textbf{Boxes}} \\
\midrule
\multicolumn{5}{@{}l}{\textbf{FAIR1M v2}} \\
Train (Original) & 33,598 & 507,923 & 3,931 & 511,854 \\
Train (Base-Filtered) & 31,439 & 507,923 & 0 & 507,923 \\
Val (Evaluation) & 16,110 & 245,212 & 3,964 & 249,176 \\
\midrule
\multicolumn{5}{@{}l}{\textbf{FGVC-Aircraft}} \\
Train+Val (Original) & 6,667 & 5,337 & 1,330 & 6,667 \\
Train+Val (Base-Filtered) & 5,337 & 5,337 & 0 & 5,337 \\
Test (Evaluation) & 3,333 & 2,663 & 670 & 3,333 \\
\bottomrule
\end{tabular*}
  \par\vspace*{3pt}
\end{minipage}\par

\section{Additional Experimental Results}
\label{sec:additional-experiments}

\subsection{Visualization of Detection Results}
\begin{figure}[!tbp]
\captionsetup{type=figure,position=bottom,skip=6pt}
\centering
\begingroup
\setlength{\tabcolsep}{1pt}
\begin{tabular}{@{}cc@{}}
\includegraphics[width=0.417\columnwidth]{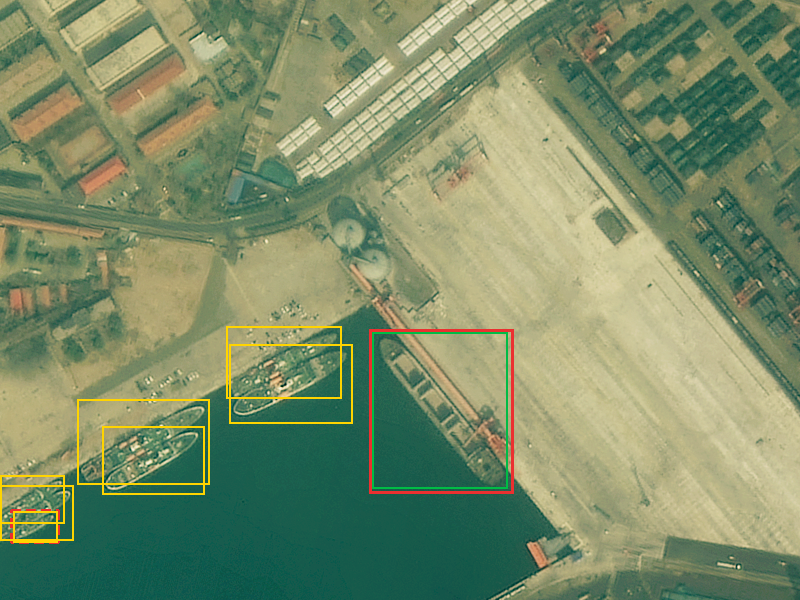} &
\includegraphics[width=0.417\columnwidth]{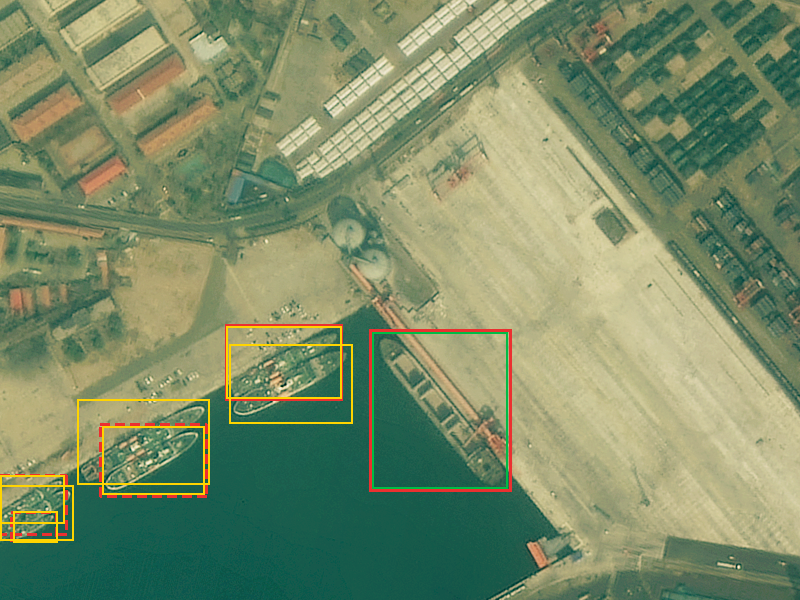} \\[2pt]
\includegraphics[width=0.417\columnwidth]{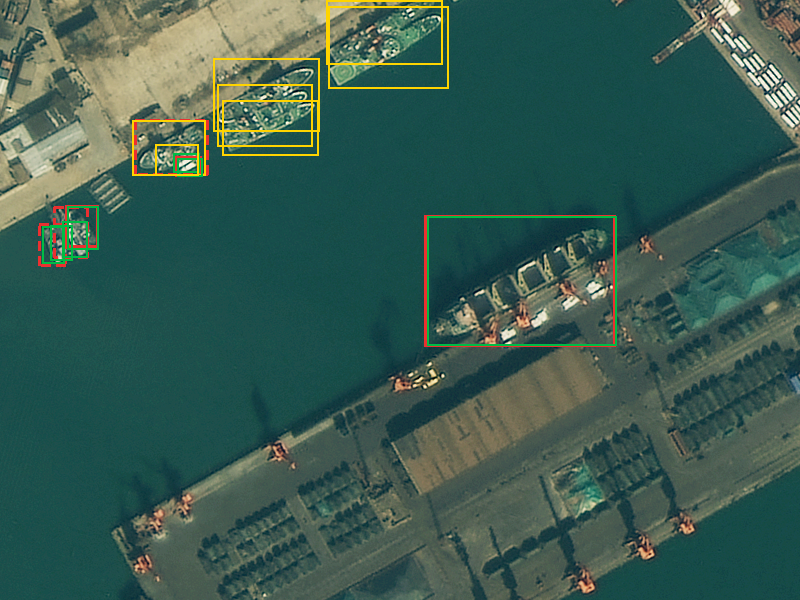} &
\includegraphics[width=0.417\columnwidth]{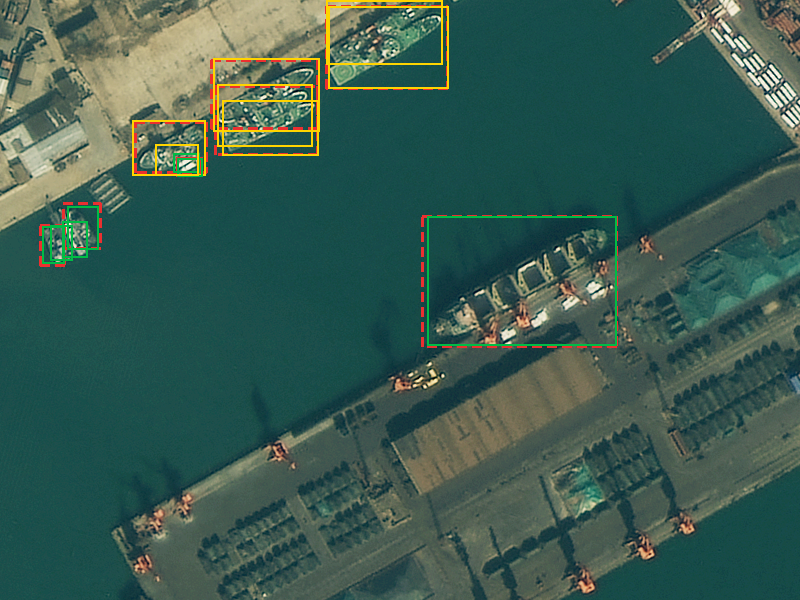} \\[2pt]
\small (a) & \small (b)
\end{tabular}
\par\vspace{2pt}
{\scriptsize
\textcolor[RGB]{0,200,83}{\rule{8pt}{1.2pt}}~Base GT\quad
\textcolor[RGB]{255,193,7}{\rule{8pt}{1.2pt}}~Novel GT\par
\textcolor[RGB]{255,70,70}{\rule{8pt}{1.2pt}}~Correct L0/L1\quad
\tikz[baseline=-0.5ex]{\draw[draw={rgb,255:red,255;green,70;blue,70},line width=1.2pt,dash pattern=on 2pt off 1pt] (0,0)--(10pt,0);}~Correct L0 only\par}
\endgroup
\caption{Comparison on the FAIR1M v2 validation set: (a) HCC; (b) Grounding DINO + Proposed Method. Green and yellow boxes denote base and novel GT. Solid red boxes indicate correct L0/L1 predictions; dashed red boxes indicate correct L0 but incorrect L1 predictions. Our method recalls more objects through correct L0 parent-category predictions.}
\label{fig:visualization_fair1m_val}
\end{figure}

\Cref{fig:visualization_fair1m_val} compares Grounding DINO equipped with the proposed method against HCC, showing predictions with confidence scores $\geq 0.4$. Small objects provide limited fine-grained visual cues, making L1 recognition challenging for both methods. Nevertheless, our method recalls more objects through correct L0 parent-category predictions.

\subsection{Learned Exponents for Base Categories}
We further examine how the exponents learned for base categories vary across network layers. On FAIR1M v2, the learned exponents generally increase from earlier to later network layers (\cref{fig:abla_hcon_exp}). Smaller exponents in earlier layers may limit suppression from uncertain parent predictions, while progressively refined features support stronger hierarchical constraints in later layers. On FGVC-Aircraft, we find that the learned exponents remain close to 1 across layers. This stability may reflect reliable family recognition supported by the prominent aircraft and relatively simple scenes in FGVC-Aircraft.

\begin{figure}[!tbp]
\captionsetup{type=figure,position=bottom,skip=6pt}
\centering
\definecolor{expblue}{RGB}{97,108,140}
\definecolor{expteal}{RGB}{86,140,135}
\definecolor{exporange}{RGB}{217,95,24}
\makebox[\columnwidth][c]{\hspace*{-6pt}%
\begin{tikzpicture}
\begin{axis}[
  width=0.85\columnwidth,
  height=0.39\columnwidth,
  font=\small,
  xlabel={Network layer},
  xlabel style={yshift=2pt},
  ylabel={Exponent $\alpha$},
  xmin=-0.25, xmax=6.25,
  ymin=0.68, ymax=1.08,
  xtick={0,1,2,3,4,5,6},
  xticklabels={E,D1,D2,D3,D4,D5,D6},
  ytick={0.7,0.8,0.9,1.0},
  axis lines=left,
  axis line style={black!70,line width=0.5pt},
  tick align=outside,
  tick style={black!60,line width=0.4pt},
  major tick length=2pt,
  ymajorgrids=true,
  grid style={black!12,line width=0.3pt},
  legend columns=3,
  legend style={draw=none,fill=none,font=\footnotesize,
    at={(0.5,1.02)},anchor=south},
  clip=true
]
\addplot[expblue,line width=1pt,mark=*,mark size=2pt]
  coordinates {(0,0.8693) (1,0.8721) (2,0.9022) (3,0.9137)
               (4,0.9203) (5,0.9345) (6,0.9398)};
\addlegendentry{Mean}
\addplot[expteal,line width=1pt,dashed,mark=square*,mark size=2pt]
  coordinates {(0,0.7169) (1,0.7411) (2,0.8012) (3,0.8130)
               (4,0.8354) (5,0.8631) (6,0.8788)};
\addlegendentry{Minimum}
\addplot[exporange,line width=1pt,dashdotted,mark=triangle*,mark size=2.3pt]
  coordinates {(0,0.9876) (1,0.9612) (2,1.0168) (3,1.0072)
               (4,1.0121) (5,1.0025) (6,1.0040)};
\addlegendentry{Maximum}
\end{axis}
\end{tikzpicture}%
\hspace*{6pt}}
\caption{Layer-wise statistics of the exponents $\alpha$ learned in hierarchy-guided query learning with Grounding DINO on FAIR1M v2. Mean, minimum, and maximum values are computed across the 27 base categories after 12 epochs of fine-tuning. E denotes the encoder, and D1--D6 denote the decoder layers.}
\label{fig:abla_hcon_exp}
\end{figure}

\subsection{Ablation of Level Weights}
The hierarchical multi-label classification loss uses $w_{L0}$ and $w_{L1}$ to balance the contributions of L0 and L1. We examine these weights using Grounding DINO on FGVC-Aircraft, with all proposed components enabled except VLM classification score fusion to isolate their influence on the detector's classification scores. As shown in \cref{fig:abla_lweights}, setting $w_{L0}=0.25$ and $w_{L1}=0.75$ yields the best results at both levels. This weighting scheme is used in all other experiments.

\par\addvspace{4pt}\noindent\begin{minipage}{\columnwidth}
\captionsetup{type=figure,position=bottom,skip=6pt}
\centering
\definecolor{hmblue}{RGB}{97,108,140}
\definecolor{hmteal}{RGB}{86,140,135}
\makebox[\columnwidth][c]{\hspace*{-6pt}%
\begin{tikzpicture}
\begin{axis}[
  width=0.85\columnwidth,
  height=0.39\columnwidth,
  font=\small,
  xlabel={$w_{L0}$ ($w_{L1}=1-w_{L0}$)},
  xlabel style={yshift=2pt},
  ylabel={$\overline{\text{AP}}$},
  xmin=0.05, xmax=0.95,
  ymin=16, ymax=56,
  y coord trafo/.code={\pgfmathparse{#1>40 ? #1-18 : #1}},
  y coord inv trafo/.code={\pgfmathparse{#1>26 ? #1+18 : #1}},
  xtick={0.10,0.25,0.50,0.75,0.90},
  xticklabels={0.10,0.25,0.50,0.75,0.90},
  ytick={16,20,24,46,50,54},
  yticklabels={16,20,24,46,50,54},
  axis lines=left,
  axis line style={black!70,line width=0.5pt},
  tick align=outside,
  tick style={black!60,line width=0.4pt},
  major tick length=2pt,
  ymajorgrids=true,
  grid style={black!12,line width=0.3pt},
  legend columns=2,
  legend cell align=left,
  legend style={draw=none,fill=none,font=\small,
    at={(0.5,1.02)},anchor=south,column sep=10pt},
  clip=false
]
\addplot[hmblue,line width=1pt,mark=*,mark size=2pt]
  coordinates {(0.10,49.3) (0.25,54.2) (0.50,48.7) (0.75,46.7) (0.90,50.9)};
\addlegendentry{L0}
\addplot[hmteal,line width=1pt,dashed,mark=square*,mark size=1.9pt]
  coordinates {(0.10,20.9) (0.25,22.6) (0.50,20.4) (0.75,19.2) (0.90,19.1)};
\addlegendentry{L1}
\draw[white,line width=3pt]
  (axis description cs:0,0.430) -- (axis description cs:0,0.480);
\draw[black!70,line width=0.6pt]
  ([xshift=-2.5pt,yshift=-1.5pt]axis description cs:0,0.440) --
  ([xshift=2.5pt,yshift=1.5pt]axis description cs:0,0.440);
\draw[black!70,line width=0.6pt]
  ([xshift=-2.5pt,yshift=-1.5pt]axis description cs:0,0.470) --
  ([xshift=2.5pt,yshift=1.5pt]axis description cs:0,0.470);
\end{axis}
\end{tikzpicture}%
\hspace*{6pt}}
\caption{Ablation of level weights in the hierarchical multi-label classification loss using Grounding DINO on FGVC-Aircraft. Curves show the harmonic mean of base and novel AP at L0 and L1 as $w_{L0}$ varies, with $w_{L1}=1-w_{L0}$.}
\label{fig:abla_lweights}
\end{minipage}\par

\end{document}